\pdfoutput=1
\documentclass[10pt,cameraready]{ieeeconf}
\usepackage{booktabs,multirow}
\usepackage{stfloats,placeins}
\usepackage{amsmath,amssymb}
\usepackage{array}
\usepackage{graphicx}
\usepackage{microtype}

\title{DualChainME: Dual-Stream Denoising with Holistic and Chain Views for Text-Based Human Motion Editing}

\addauthor{Xinyang Yuan}{1}
\addauthor{Yu Xie}{2,3}
\addauthor{Peng Cheng}{1,4,5}
\addauthor{Youqiang Gui}{1}
\addauthor{Yiguo Zhu}{1}
\addauthor{Fanglong Wu}{1}
\addaffiliation{1}{National Key Laboratory of Fundamental Science on Synthetic Vision, Sichuan University}
\addaffiliation{2}{School of Information and Electronics, Beijing Institute of Technology}
\addaffiliation{3}{National Key Laboratory of Science and Technology on Space-Born Intelligent Information Processing}
\addaffiliation{4}{College of Aeronautics and Astronautics, Sichuan University}
\addaffiliation{5}{Robotic Satellite Key Laboratory of Sichuan Province}
\thanks{This work has been submitted to the IEEE for possible publication. Copyright may be transferred without notice, after which this version may no longer be accessible.}
\begin{document}
\maketitle
\vspace{-8mm}
\begin{abstract}
In text-based human motion editing, moving one limb requires timing with the body.
Shared source features let edited and unedited limbs mix.
Isolating limbs can disrupt coordination.
We propose DualChainME, a diffusion editor separating source access from target coordination.
One stream reads the full source.
The other limits source access to each kinematic chain's own tokens.
Source anchoring pulls predictions toward the source, limiting deviation.
Cross-chain target attention lets chains exchange target features.
Symmetric three-branch supervision trains both streams and their combination to predict the same complete edit.
For the fused embedding, additional margin triplet supervision favors the matching instruction over a negative prompt.
At inference, dual-endpoint fusion (Dual-EP) averages clean motions from separate trajectories.
On MotionFix, DualChainME lowers Test-Set average rank (AvgR) by 12\% over OmniME and raises R@1.
Fusion limits chain deviation.
The R@1 lead widens on unseen sources.
On zero-shot STANCE, Batch R@1 rises 17\% relative.
\end{abstract}

\section{Introduction}

Text-based human motion editing~\cite{athanasiou2024motionfix} modifies a source motion according to a text instruction.
It supports animation~\cite{jiang2024autonomous}, human--robot interaction~\cite{mascaro2024robot}, and behavior simulation~\cite{luo2024universal}.
Consider ``\emph{raise the right hand}'' while both hands are moving.
The source motion supplies the timing and posture for this edit.
The right hand must rise in time with the body, while the left hand stays on its original path.
However, the unmentioned left hand may deviate, and the edit may be mistimed.
For example, given ``\emph{get up in the end},'' the person may stand up early and sit back down.
Letting every limb read the whole source mixes edited and unedited limbs, but isolating limbs can disrupt coordination.

SimMotionEdit~\cite{li2025simmotionedit} and OmniME~\cite{shi2026omnime} model all joints in a single Transformer.
Source features of edited and unedited joints then mix, letting edits leak into unintended limbs.
Grouping joints by body part limits this mixing~\cite{athanasiou2023sinc,zhang2023finemogen,huang2024controllable}.
However, keeping limbs isolated throughout denoising can disrupt their timing.

We propose DualChainME, in which limbs coordinate through cross-chain attention on the evolving target but do not read each other's source tokens directly (Fig.~\ref{fig:overview}).
DualChainME runs a holistic stream (Stream~H) and a chain stream (Stream~C) in parallel.
Stream~H reads the full source.
Each chain in Stream~C reads only its own source tokens.
Source anchoring draws predictions toward the source to limit deviation.
Cross-chain target attention lets chains exchange target features.
This split reduces unmentioned-chain deviation while maintaining target coordination.
Averaging can hide one stream's errors. Symmetric three-branch supervision therefore trains both streams and their learned combination on the same complete edit.
On the fused embedding, additional triplet supervision favors the matching instruction over a negative prompt.
Our contributions are threefold:
\begin{itemize}
    \item We propose DualChainME. It separates source access from target coordination. One stream reads the full source. The other reads only its own chain tokens and uses source anchoring.
    \item Training uses symmetric three-branch supervision and additional triplet supervision on the fused embedding. At inference, dual-endpoint fusion (Dual-EP) averages the clean endpoints of two separate trajectories with equal weight.
    \item On MotionFix and zero-shot STANCE Adjustment, DualChainME beats OmniME on all retrieval metrics. Its R@1 lead widens on unseen sources, and unmentioned-chain deviation falls.
\end{itemize}
\section{Related work}

\noindent
\textbf{Text-based human motion editing.}
Unlike text-to-motion generation~\cite{guo2022generating,tevethuman,chen2023executing,zhang2024motiondiffuse}, editing must preserve unspecified movements.
Early editors used masks~\cite{kim2023flame}, attention queries~\cite{raab2024monkey}, or discrete tokens~\cite{pinyoanuntapong2024mmm}.
MotionFix~\cite{athanasiou2024motionfix} introduced source--text--target triplets and a holistic Transformer baseline.
SimMotionEdit~\cite{li2025simmotionedit} predicts frame-wise source--target similarity to guide preservation in a full-body denoiser.
Cross-Axis~\cite{han2026crossaxis} fuses joint- and time-axis branches over the full source into one diffusion trajectory and predicts joint-wise differences. TM-Edit~\cite{zheng2026tmedit} applies temporal soft masks to full-body source features.
TANM~\cite{lv2026tanm} modulates diffusion noise and boundary masks along one trajectory.
OmniME~\cite{shi2026omnime} applies intermediate, preservation, and alignment losses within one stream. DualChainME adapts that stream as Stream~H. It adds Stream~C, three-branch supervision, and additional triplet supervision on the fused embedding.
Other editors scale training data or broaden task scope.
MotionReFit~\cite{jiang2025dynamic} blends body parts to synthesize triplets. A discriminator-based coordinator guides its full-body editor. We train on the original MotionFix triplets.
MotionLab~\cite{guo2025motionlab} unifies generation and editing in one network that reads the entire source. DualChainME focuses on editing, with holistic and chain streams in parallel.
MotionMaster~\cite{jiang2026motionmaster} fine-tunes a multimodal large language model. We learn from paired edits and use no such model.
The diffusion-based editors above follow a single trajectory. Stream~C instead restricts source access by chain and stays on a separate trajectory from Stream~H until fusion.

\noindent
\textbf{Part-aware modeling and model combination.}
Part-aware models compose body parts~\cite{athanasiou2023sinc} or timelines~\cite{athanasiou2022teach,petrovich2024multi}. Others model fine-grained details~\cite{zhang2023finemogen} or hierarchies~\cite{gao2024guess}. Still others edit part codes~\cite{huang2024controllable} or tokens~\cite{guo2026pamg}.
We model chains and the full body in parallel for local control and whole-body coordination.
Composable diffusion~\cite{liu2022compositional} sums scores at every step. Independent ensembles~\cite{krogh1995neural} average outputs without joint feedback.
Unlike both, our streams see the source differently. We supervise their learned combination and average only clean endpoints.
\section{Method}

\subsection{Problem formulation}
\label{sec:preliminary}

Given a source motion $\mathbf{X}$ and an instruction, the editor predicts a clean motion $\mathbf{X}_0$ that makes the requested change and preserves other movements.
Each frame $\mathbf{x}_i=[\mathbf{g}_i,\mathbf{r}_i,\mathbf{p}_i]\in\mathbb{R}^D$ combines global pelvis motion, 6D rotations of non-pelvis joints~\cite{zhou2019continuity}, and local positions of all joints.
At diffusion step $t$, each denoiser reads the noisy target $\mathbf{X}_t$, the source, and the instruction to recover $\mathbf{X}_0$.

\begin{figure*}[t]
    \centering
    \includegraphics[width=0.97\linewidth]{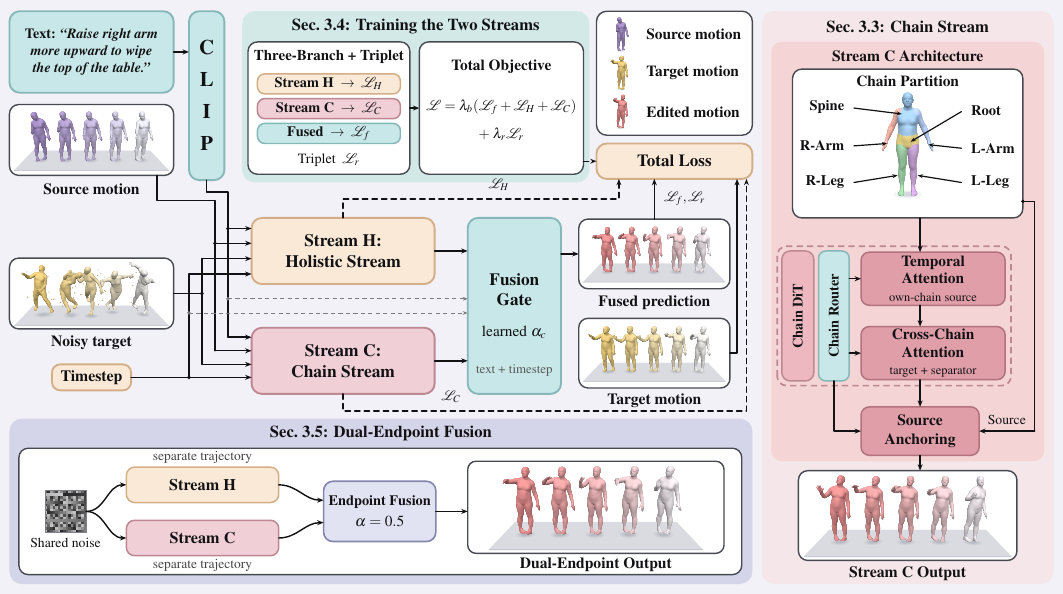}
    \caption{\textbf{Overview of DualChainME.} Both streams use source motion and CLIP-encoded text. Stream~H models all joints together. Stream~C encodes each chain from its own source tokens. It coordinates chains through target features. The source motion anchors its predictions. Training supervises both streams and their learned combination. A triplet loss guides the fused embedding. At inference, both streams denoise separately from shared noise. Their clean endpoints are averaged.}
    \label{fig:overview}
\end{figure*}

\subsection{Parallel denoising}
\label{sec:dual_stream}

DualChainME's two streams (Fig.~\ref{fig:overview}) have separate parameters and states but share the noisy training target $\mathbf{X}_t$.
Intermediate and final blocks predict complete clean motions for multi-layer supervision. Each stream pools target features for alignment. It also predicts frame-wise edit-intensity classes~\cite{shi2026omnime}.
Stream~H adapts OmniME~\cite{shi2026omnime} to condition edits on the instruction and all source channels. Each timestep-conditioned diffusion transformer (DiT) block~\cite{peebles2023scalable} joins source and noisy target tokens with a separator. Each target frame thus has full source access. The last block of Stream~H predicts $\hat{\mathbf{X}}^H$.

\subsection{Chain stream}

\noindent
\textbf{Chain partition and Chain DiT.}
Stream~C partitions the $D$ channels into $C$ disjoint kinematic chains $\mathcal{I}_c$ ($\bigsqcup_{c=1}^{C}\mathcal{I}_c=\{1,\dots,D\}$). The partition keeps each joint's rotations and positions in the same chain.
Following the kinematic tree, the chains cover the root and pelvis, spine and head, and four limbs.
Separate projections and conditioning encoders process each chain motion $\mathbf{X}_c$.
Within each Chain DiT block, temporal attention reads source tokens only from the same chain.
Target and separator tokens then exchange features across chains at matching positions to maintain coordination.

\noindent
\textbf{Chain router.}
The chain router combines the text embedding $\mathbf{e}$, timestep embedding $\phi(t)$, and chain $c$'s mean source feature into a state $\mathbf{u}_c$. This state shifts each chain's timestep embedding linearly and adjusts source anchoring.
At block $\ell$, it predicts a channel-wise $\boldsymbol{\Delta}_{c,\ell}$ from $\mathbf{u}_c$. The cross-chain attention output is scaled by $1+\tanh(\boldsymbol{\Delta}_{c,\ell})\in(0,2)^{d}$. Here $d$ is the per-chain width, and the scale equals one when $\boldsymbol{\Delta}_{c,\ell}=\mathbf{0}$.

\noindent
\textbf{Source anchoring.}
At frame $i$, chain $c$ predicts a logit $a_{c,i}$ from its source and target features and $\mathbf{u}_c$.
With a learned chain scale $s_c$ and sigmoid $\sigma$, the gate $\gamma_{c,i}$ draws the raw prediction $\mathbf{b}_{c,i}$ toward the length-aligned source $\tilde{\mathbf{x}}_{c,i}$:
\begin{equation}
\gamma_{c,i}=\tanh(s_c)\,\sigma(a_{c,i}),\quad
\hat{\mathbf{x}}_{c,i}^C=\mathbf{b}_{c,i}+\gamma_{c,i}\bigl(\tilde{\mathbf{x}}_{c,i}-\mathbf{b}_{c,i}\bigr).
\label{eq:source_anchor}
\end{equation}
Each $s_c$ starts at $0$, so anchoring is initially disabled. After training, every $s_c$ is positive. We resample the source linearly when lengths differ and concatenate chain outputs into $\hat{\mathbf{X}}^C$.

\subsection{Training the two streams}
\label{sec:fusion_supervision}

\noindent
\textbf{Fusion gate.}
A network with LayerNorm and SiLU maps text and timestep embeddings to per-chain scores $\{g_c\}_{c=1}^{C}$.
The weight $\alpha_c$ is shared across frames, with midpoint $\alpha_0$ and half-range $\rho<\min(\alpha_0,1-\alpha_0)$. so both $\alpha_c$ and $1-\alpha_c$ stay strictly between 0 and 1:
\begin{equation}
\alpha_c=\alpha_0+\rho\tanh(g_c),\quad
\hat{\mathbf{X}}_c^f=(1-\alpha_c)\,\hat{\mathbf{X}}_c^H+\alpha_c\,\hat{\mathbf{X}}_c^C.
\label{eq:fused_pred}
\end{equation}

\noindent
\textbf{Symmetric three-branch supervision.}
Opposing errors can cancel in Eq.~(\ref{eq:fused_pred}), masking inaccurate edits.
We therefore give $\hat{\mathbf{X}}^f$, $\hat{\mathbf{X}}^H$, and $\hat{\mathbf{X}}^C$ equal weight, each supervised against $\mathbf{X}_0$.
Each branch loss ($q\in\{f,H,C\}$) sums OmniME's weighted reconstruction, intermediate-layer, preservation, edit-intensity, and alignment terms~\cite{shi2026omnime}:
\begin{equation}
\mathcal{L}_q=\mathcal{L}_{\mathrm{rec}}^{(q)}+\mathcal{L}_{\mathrm{ret}}^{(q)}+\mathcal{L}_{\mathrm{pre}}^{(q)}+\mathcal{L}_{\mathrm{cls}}^{(q)}+\mathcal{L}_{\mathrm{aln}}^{(q)}.
\label{eq:branch_loss}
\end{equation}

\noindent
\textbf{Additional triplet supervision.}
OmniME's alignment term is already a triplet loss.
$\mathcal{L}_r$ strengthens this ranking supervision on the fused embedding, with margin $m$. It supervises both streams and the gate.
Projecting pooled target features to $\mathbf{z}^H$ and $\mathbf{z}^C$ gives the fused embedding:
\begin{equation}
\mathbf{z}^f=(1-\bar{\alpha}_{\mathrm{ch}})\mathbf{z}^H+\bar{\alpha}_{\mathrm{ch}}\mathbf{z}^C,\qquad \bar{\alpha}_{\mathrm{ch}}=\frac{1}{C}\sum_{c=1}^{C}\alpha_c.
\label{eq:fused_embedding}
\end{equation}
Frozen text features of the paired prompt and a random non-matching prompt are projected to $\mathbf{t}^+$ and $\mathbf{t}^-$.
For a batch of size $B$, the loss is:
\begin{equation}
\mathcal{L}_r = \frac{1}{B}\sum_{j=1}^{B}
  \bigl[\|\mathbf{z}_j^f-\mathbf{t}_j^+\|_2
  -\|\mathbf{z}_j^f-\mathbf{t}_j^-\|_2+m\bigr]_+,
\label{eq:loss_retr}
\end{equation}
where $[x]_+=\max(x,0)$. The total objective is
\begin{equation}
\mathcal{L} = \lambda_b(\mathcal{L}_f + \mathcal{L}_H + \mathcal{L}_C)
  + \lambda_r\mathcal{L}_r.
\label{eq:loss_total_retr}
\end{equation}

\subsection{Dual-endpoint fusion}
\label{sec:dual_ep}

Both streams share the initial and per-step sampling noise and use classifier-free guidance~\cite{ho2022classifier} with source scale $w_s$ and text scale $w_t$.
Each updates its own noisy state from its guided prediction.
After the last step, Dual-EP averages the clean predictions with equal weight $\alpha=0.5$ before pose decoding, giving \mbox{$\hat{\mathbf{X}}_0=(\hat{\mathbf{X}}^H+\hat{\mathbf{X}}^C)/2$}.

Averaging can offset errors when the streams disagree.
For reference $\mathbf{R}$, let $\mathbf{e}_b=\hat{\mathbf{X}}^b-\mathbf{R}$ ($b\in\{H,C\}$).
With Stream~C weight $\alpha\in[0,1]$, the error is $\mathbf{e}_{\alpha}=(1-\alpha)\mathbf{e}_H+\alpha\mathbf{e}_C$.
The ensemble error decomposition~\cite{krogh1995neural} yields:
\begin{equation}
\begin{aligned}
\|\mathbf{e}_{\alpha}\|^2
&=(1-\alpha)\|\mathbf{e}_H\|^2+\alpha\|\mathbf{e}_C\|^2\\
&\quad-\alpha(1-\alpha)\|\mathbf{e}_H-\mathbf{e}_C\|^2.
\end{aligned}
\label{eq:error_decomposition}
\end{equation}
The first two terms form a weighted mean of squared errors. The last subtracts the diversity bonus $\alpha(1-\alpha)\|\mathbf{e}_H-\mathbf{e}_C\|^2$, which peaks at $\alpha=0.5$. Equal averaging beats both streams whenever $\|\mathbf{e}_H-\mathbf{e}_C\|^2>2\bigl|\|\mathbf{e}_H\|^2-\|\mathbf{e}_C\|^2\bigr|$.
In training, per-chain $\alpha_c$ weights the motion fusion. Its mean $\bar{\alpha}_{\mathrm{ch}}$ weights the fused embedding, so $\mathcal{L}_r$ supervises the gate through the mean. At inference, Dual-EP combines only final clean endpoints, where both streams have comparable standalone errors (Table~\ref{tab:stream_ablation}). Fixed $\alpha=0.5$ gives the diversity term its largest coefficient. It also removes the need to estimate endpoint weights from intermediate gates.
\section{Experiments and results}
\label{sec:experiments}

\begin{table*}[t]
\centering
\caption{\textbf{Generated-to-target retrieval on MotionFix and STANCE Adjustment.} Recall R@$k$ (\%) and mean rank AvgR in Batch and Test-Set settings; STANCE Adjustment is zero-shot from MotionFix. Baselines are published, except $^\dagger$, reproduced with the official checkpoint. $^*$ The DiT receives no explicit text conditioning.}
\label{tab:retrieval_results_1}\label{tab:stance_results}
\footnotesize
\setlength{\tabcolsep}{2.5pt}
\begin{tabular*}{\textwidth}{@{\extracolsep{\fill}}lllcccccccc@{}}
\toprule
\multirow{2}{*}{Dataset} & \multirow{2}{*}{Method} & \multirow{2}{*}{Venue} &
\multicolumn{4}{c}{Generated-to-Target (Batch)} & \multicolumn{4}{c}{Generated-to-Target (Test Set)} \\
\cmidrule(lr){4-7}\cmidrule(lr){8-11}
& & & R@1$\uparrow$ & R@2$\uparrow$ & R@3$\uparrow$ & AvgR$\downarrow$
& R@1$\uparrow$ & R@2$\uparrow$ & R@3$\uparrow$ & AvgR$\downarrow$ \\
\midrule
\multirow{10}{*}{MotionFix} & MDM~\cite{tevethuman} & ICLR'23 & 4.03 & 7.56 & 10.48 & 15.55 & 0.10 & 0.10 & 0.10 & --- \\
 & MDM-BP~\cite{athanasiou2024motionfix} & SIGGRAPH Asia'24 & 39.10 & 50.09 & 54.84 & 6.46 & 8.69 & 14.71 & 18.36 & 180.99 \\
 & TMED~\cite{athanasiou2024motionfix} & SIGGRAPH Asia'24 & 62.90 & 76.51 & 83.06 & 2.71 & 14.51 & 21.72 & 28.73 & 56.63 \\
 & MotionReFit~\cite{jiang2025dynamic} & CVPR'25 & 66.33 & 80.05 & 84.98 & 2.64 & --- & --- & --- & --- \\
 & SimMotionEdit~\cite{li2025simmotionedit} & CVPR'25 & 70.62 & 82.92 & 88.12 & 2.38 & 25.49 & 39.33 & 49.21 & 23.49 \\
 & SimMotionEdit$^*$~\cite{li2025simmotionedit} & CVPR'25 & 71.04 & 83.96 & 89.58 & 2.22 & 26.88 & 44.27 & 51.98 & 20.88 \\
 & Cross-Axis~\cite{han2026crossaxis} & CVPR'26 & 74.38 & 88.54 & 92.08 & 1.92 & 29.45 & 45.26 & 54.55 & 16.42 \\
 & OmniME~\cite{shi2026omnime} & CVPR'26 & 77.29 & 88.54 & 91.88 & 1.79 & 32.02 & 50.20 & 59.88 & 13.06 \\
 & OmniME$^\dagger$~\cite{shi2026omnime} & CVPR'26 & 77.29 & 88.33 & 91.88 & 1.78 & 31.23 & 49.60 & 59.29 & 13.23 \\
 & DualChainME (Ours) & --- & \textbf{78.75} & \textbf{89.38} & \textbf{93.54} & \textbf{1.66} & \textbf{32.81} & \textbf{50.40} & \textbf{60.28} & \textbf{11.47} \\
\midrule
\multirow{4}{*}{STANCE} & OmniME$^\dagger$~\cite{shi2026omnime} & CVPR'26 & 23.96 & 36.46 & 44.27 & 7.72 & 4.07 & 8.65 & 10.69 & 85.02 \\
 & Stream~H only & --- & 21.35 & 35.94 & 45.31 & 7.69 & 4.83 & 9.16 & 11.45 & 85.82 \\
 & Stream~C only & --- & 25.52 & 37.24 & 47.14 & 7.63 & 4.83 & 7.89 & \textbf{13.23} & 82.98 \\
 & DualChainME (Ours) & --- & \textbf{28.12} & \textbf{41.67} & \textbf{52.34} & \textbf{6.78} & \textbf{5.34} & \textbf{10.94} & \textbf{13.23} & \textbf{72.80} \\
\bottomrule
\end{tabular*}
\end{table*}

\subsection{Setting}
\label{sec:setup}

\begin{figure*}[t]
    \centering
    \includegraphics[width=0.92\linewidth]{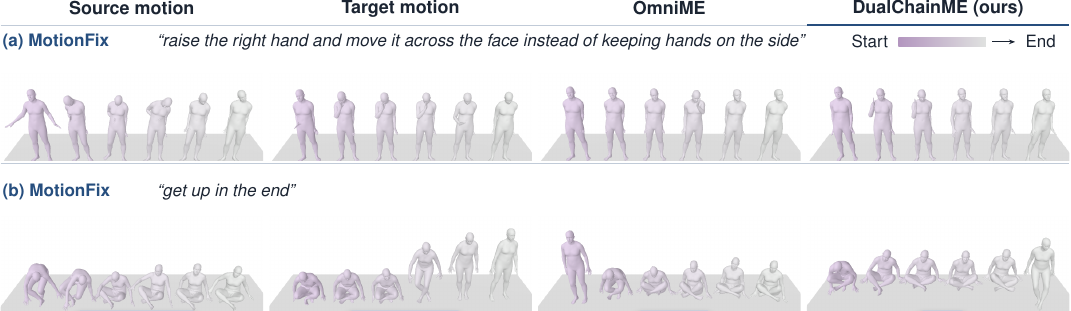}
    \caption{\textbf{Qualitative comparison on MotionFix.} Source, target, OmniME~\cite{shi2026omnime}, and DualChainME edits; frame colors run from lavender (first) to light gray (last).}
    \label{fig:qualitative}
\end{figure*}
\begin{table*}[t]
\centering
\caption{\textbf{Retrieval and local motion errors on MotionFix.} The parameter-matched Holistic DiT with additional triplet supervision uses wider feed-forward layers. Two holistic streams use the same endpoint averaging as DualChainME. Unseen-Source ranks each query against all test targets. Chain errors (cm, lower is better) use the keyword subset. OmniME Batch and Test Set results are published; $^\dagger$ marks official-checkpoint reproductions on Unseen-Source and chain errors.}
\label{tab:stream_ablation}\label{tab:unseen_preservation}
\footnotesize
\setlength{\tabcolsep}{3pt}
\begin{tabular*}{\textwidth}{@{\extracolsep{\fill}}lcccccccc@{}}
\toprule
\multirow{2}{*}{Variant} & \multicolumn{2}{c}{Generated-to-Target (Batch)} & \multicolumn{2}{c}{Generated-to-Target (Test Set)} &
\multicolumn{2}{c}{Unseen-Source} & \multicolumn{2}{c}{Chain error (cm)} \\
\cmidrule(lr){2-3}\cmidrule(lr){4-5}\cmidrule(lr){6-7}\cmidrule(lr){8-9}
& R@1$\uparrow$ & AvgR$\downarrow$ & R@1$\uparrow$ & AvgR$\downarrow$
& R@1$\uparrow$ & AvgR$\downarrow$ & Preservation$\downarrow$ & Edit$\downarrow$ \\
\midrule
OmniME / OmniME$^\dagger$~\cite{shi2026omnime} & 77.29 & 1.79 & 32.02 & 13.06 & 28.35 & 16.55 & 5.00 & 10.18 \\
Holistic DiT & 77.08 & 1.77 & 31.82 & 12.71 & 29.92 & 17.84 & 5.04 & 10.11 \\
Param.-matched Holistic + triplet & 72.92 & 1.94 & 27.87 & 14.48 & 26.77 & 19.22 & 5.09 & 10.43 \\
Two holistic streams & 76.46 & 1.73 & 30.63 & 12.50 & 29.92 & 16.85 & 4.90 & 10.20 \\
\midrule
Stream~H only & 73.33 & 1.97 & 27.27 & 16.12 & 25.98 & 21.14 & 5.42 & 11.18 \\
Stream~C only & 76.46 & 1.93 & 28.66 & 15.65 & 27.95 & 18.30 & 5.41 & 11.01 \\
Non-kinematic & 76.88 & 1.79 & 31.23 & 14.35 & 28.74 & 18.70 & 4.79 & 10.10 \\
In-loop fusion & 77.50 & 1.81 & 31.23 & 13.99 & 27.95 & 18.67 & 4.67 & 10.12 \\
\midrule
DualChainME (Ours) & \textbf{78.75} & \textbf{1.66} & \textbf{32.81} & \textbf{11.47} & \textbf{33.86} & \textbf{14.68} & \textbf{4.66} & \textbf{10.01} \\
\bottomrule
\end{tabular*}
\end{table*}

\noindent
\textbf{Datasets and evaluation metrics.}
Following prior work~\cite{li2025simmotionedit,han2026crossaxis,shi2026omnime}, we train and test on MotionFix~\cite{athanasiou2024motionfix} and test zero-shot transfer on STANCE Adjustment from MotionReFit~\cite{jiang2025dynamic}.
A pretrained TMR model~\cite{petrovich2023tmr} embeds edits and targets and ranks 32 candidates (Batch) or all test targets (Test-Set). We report R@$k$ ($k\in\{1,2,3\}$) and average rank (AvgR). Unseen-Source retrieval ranks against all test targets but excludes queries whose exact source segment (recording and timestamps) appears in training.
For chain errors, instruction keywords identify mentioned chains. Keyword-free instructions are excluded. Preservation error is mean joint distance to the root-aligned source on unmentioned chains. Edit error is mean joint distance to the target on mentioned chains.

\noindent
\textbf{Implementation.}
We use OmniME's official checkpoint for Unseen-Source retrieval, chain errors, and STANCE Adjustment results.
Following OmniME, we use 300 diffusion steps (cosine schedule), frozen CLIP ViT-L/14 features, and guidance scales $w_s=w_t=2$. We train with AdamW for 1,440 epochs (learning rate $10^{-4}$, batch size 128). We set $\alpha_0=0.5$, $\rho=0.25$, $\lambda_b=\lambda_r=0.5$, and $m=0.2$.
Both streams use eight DiT layers, with widths 384 (Stream~H) and 128 per chain (Stream~C). Stream~H has 6 heads, and Stream~C has 4 heads per chain. OmniME and Holistic DiT have width 512.
Excluding frozen CLIP, DualChainME has 44.85M trainable parameters, and Holistic DiT (OmniME's architecture retrained from scratch) has 42.92M. The parameter-matched Holistic DiT with additional triplet supervision and the two holistic streams have comparable counts.
The appendix gives additional implementation details, ablations, and qualitative comparisons.

\subsection{Retrieval and zero-shot transfer}
\label{sec:quantitative}

\begin{figure*}[t]
    \centering
    \includegraphics[width=0.92\linewidth]{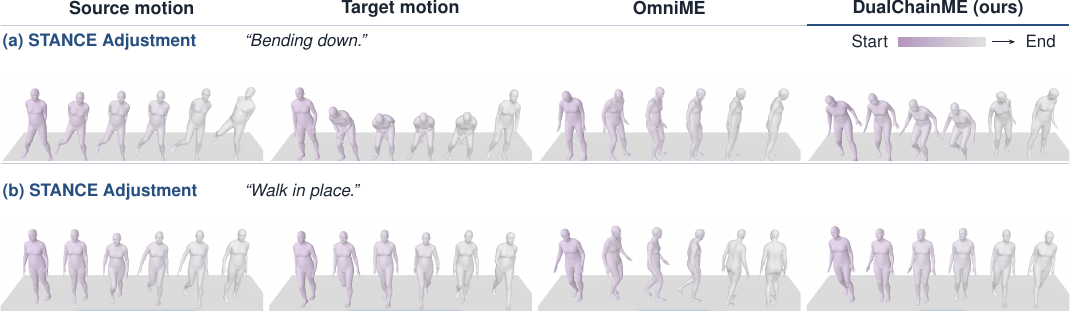}
    \caption{\textbf{Zero-shot qualitative comparison on STANCE Adjustment~\cite{jiang2025dynamic}.} Both models were trained only on MotionFix. Frame colors run from lavender (first) to light gray (last).}
    \label{fig:qualitative_stance}
\end{figure*}
\begin{table*}[t]
\centering
\caption{\textbf{Ablation studies on MotionFix.} Holistic with triplet denotes a standalone Holistic DiT retrained with additional triplet supervision $\mathcal{L}_r$. DualChainME learns per-chain gates $\alpha_c$ in training and averages endpoints equally at inference. Endpoint variants weight Stream~C by $\alpha$ (constant or step-averaged $\bar{\alpha}_c$) and Stream~H by $1-\alpha$.}
\label{tab:component_ablation}\label{tab:fusion_weight}
\footnotesize
\setlength{\tabcolsep}{3pt}
\begin{tabular*}{\textwidth}{@{\extracolsep{\fill}}llcccccccccc@{}}
\toprule
\multirow{2}{*}{Component} & \multirow{2}{*}{Variant} & \multicolumn{4}{c}{Generated-to-Target (Batch)} &
\multicolumn{4}{c}{Generated-to-Target (Test Set)} & \multicolumn{2}{c}{Unseen-Source} \\
\cmidrule(lr){3-6}\cmidrule(lr){7-10}\cmidrule(lr){11-12}
& & R@1$\uparrow$ & R@2$\uparrow$ & R@3$\uparrow$ & AvgR$\downarrow$
& R@1$\uparrow$ & R@2$\uparrow$ & R@3$\uparrow$ & AvgR$\downarrow$ & R@1$\uparrow$ & AvgR$\downarrow$ \\
\midrule
\multirow{4}{*}{Additional triplet} & Holistic with triplet & 74.17 & 84.58 & 89.38 & 1.95 & \textbf{32.81} & 47.04 & 55.73 & 16.13 & 29.53 & 22.42 \\
 & Holistic DiT & 77.08 & 86.25 & 91.25 & 1.77 & 31.82 & 48.42 & 59.68 & 12.71 & 29.92 & 17.84 \\
 & Two holistic streams without $\mathcal{L}_r$ & 78.12 & 87.92 & 92.08 & 1.74 & 29.84 & 48.22 & 58.30 & 12.62 & 29.92 & 17.17 \\
 & DualChainME without $\mathcal{L}_r$ & 77.92 & \textbf{90.00} & 91.88 & 1.67 & 30.63 & 48.81 & 57.11 & 11.98 & 29.92 & 15.56 \\
\midrule
Supervision & Without $\mathcal{L}_f$ ($\mathcal{L}_r$ retained) & \textbf{78.96} & 88.33 & \textbf{94.17} & \textbf{1.64} & 31.23 & 49.01 & 59.49 & 11.64 & 30.31 & 15.44 \\
\midrule
\multirow{2}{*}{Chain stream} & Cross-chain source attention & 77.08 & 87.71 & 92.50 & 1.74 & 31.03 & 47.43 & 58.50 & 13.13 & 33.46 & 17.62 \\
 & No source anchoring & 78.54 & 88.54 & 91.67 & 1.73 & 31.23 & 47.83 & 59.09 & 13.03 & 29.53 & 17.54 \\
\midrule
Training gate & Fixed $\alpha_c=0.50$ & 78.75 & 89.17 & 93.12 & 1.72 & 30.63 & 48.22 & 59.09 & 12.96 & 27.56 & 17.79 \\
\midrule
\multirow{3}{*}{Endpoint fusion} & $\alpha=0.25$ & 75.21 & 86.88 & 91.67 & 1.89 & 29.25 & 47.43 & 56.52 & 14.33 & 25.98 & 18.90 \\
 & $\alpha=0.75$ & 77.50 & 87.92 & 91.88 & 1.76 & 30.63 & 48.42 & 59.29 & 12.76 & 28.74 & 15.98 \\
 & Time-averaged $\bar{\alpha}_c$ & 78.54 & 88.96 & 93.54 & 1.67 & 32.02 & 49.41 & 59.68 & 11.61 & 31.10 & 14.78 \\
\midrule
\multicolumn{2}{@{}l}{DualChainME (Ours, $\alpha=0.50$)} & 78.75 & 89.38 & 93.54 & 1.66 & \textbf{32.81} & \textbf{50.40} & \textbf{60.28} & \textbf{11.47} & \textbf{33.86} & \textbf{14.68} \\
\bottomrule
\end{tabular*}
\end{table*}

\noindent
\textbf{MotionFix.}
DualChainME lowers Test-Set AvgR by 12\%, from OmniME's published 13.06 to 11.47 (Table~\ref{tab:retrieval_results_1}), and Batch AvgR from 1.79 to 1.66.
Test-Set R@1 reaches 32.81\%, up 0.79 percentage points from OmniME's published 32.02\%. The official checkpoint (OmniME$^\dagger$) yields 31.23\% in our evaluation. DualChainME ranks the target higher in both settings. The clearest gain is in AvgR.

\noindent
\textbf{STANCE Adjustment.}
The retrieval gains transfer without fine-tuning (Table~\ref{tab:stance_results}).
Batch R@1 rises from 23.96\% for OmniME$^\dagger$ to 28.12\%, a 17\% relative gain. On the full test set, R@1 rises from 4.07\% to 5.34\% and AvgR falls from 85.02 to 72.80.
Stream~C leads Stream~H on Batch R@1, 25.52\% to 21.35\%, and ties it on Test-Set R@1 at 4.83\%.
In both settings, DualChainME improves R@1 and AvgR over either stream alone.

\subsection{Unseen sources and local edits}

\noindent
On unseen sources (Table~\ref{tab:stream_ablation}), DualChainME's R@1 lead over OmniME$^\dagger$ widens from 1.58 points on the full test set (Table~\ref{tab:retrieval_results_1}) to 5.51 points. R@1 rises from 28.35\% to 33.86\%, and AvgR falls from 16.55 to 14.68.
For instructions naming a body part, DualChainME lowers unmentioned-chain error to 4.66~cm, below OmniME$^\dagger$ (5.00~cm) and either stream alone. It also lowers mentioned-chain edit error from 10.18~cm (OmniME$^\dagger$) to 10.01~cm. Compared with two holistic streams, DualChainME reduces preservation error from 4.90 to 4.66~cm and edit error from 10.20 to 10.01~cm.

\noindent
\textbf{Qualitative results.}
\label{sec:qualitative}
In Fig.~\ref{fig:qualitative}(a) (``\emph{raise the right hand}\ldots''), OmniME raises the left hand instead. DualChainME raises the right hand beside the face and keeps the left arm down.
In~(b) (``\emph{get up in the end}''), OmniME starts upright and ends seated. DualChainME rises at the end.
In Fig.~\ref{fig:qualitative_stance}(a) (``\emph{Bending down}''), the baseline stays upright. DualChainME bends and straightens.
In~(b) (``\emph{Walk in place}''), the baseline turns away. DualChainME steps facing forward. These cases illustrate that DualChainME follows the instruction more closely than OmniME.

\subsection{Ablation study}
\label{sec:ablation}

All retrained variants in Tables~\ref{tab:stream_ablation} and~\ref{tab:component_ablation} follow the same training schedule.
H alone, C alone, in-loop fusion, and all Dual-EP weight variants share one checkpoint.

\noindent
\textbf{Capacity, source views, and grouping.}
DualChainME improves Test-Set AvgR and R@1 over Holistic DiT and the parameter-matched Holistic DiT with additional triplet supervision (Table~\ref{tab:stream_ablation}). Replacing one holistic stream with Stream~C lowers Test-Set AvgR from 12.50 to 11.47, with the gate, branch losses, additional triplet supervision, and endpoint averaging fixed. It also raises full-test and Unseen-Source R@1 and lowers both chain errors.
Keeping limbs intact helps most on unseen sources. Compared with size-matched random channel groups, kinematic chains raise R@1 by 1.58 points on the test set and 5.12 points on unseen sources, and slightly reduce preservation and edit errors.

\noindent
\textbf{Fusion timing.}
Across all settings, Dual-EP improves R@1 and AvgR over either stream alone and over in-loop fusion, which feeds the mean back at each step.
On unseen sources, deferring fusion raises R@1 from 27.95\% to 33.86\% and lowers AvgR from 18.67 to 14.68.
Preservation error is almost the same as with in-loop fusion (4.66 vs.\ 4.67~cm).

\noindent
\textbf{Branch supervision.}
Adding the fused-branch loss $\mathcal{L}_f$ raises Test-Set R@1 from 31.23\% to 32.81\% and Unseen-Source R@1 from 30.31\% to 33.86\%.
Without $\mathcal{L}_f$ ($\mathcal{L}_r$ retained), the variant exceeds the full model only on Batch R@1, R@3, and AvgR.
Fused-branch supervision improves R@1 more on unseen sources than on the full test set.

\noindent
\textbf{Architecture and additional triplet supervision.}
With all five terms per branch and no $\mathcal{L}_r$, Test-Set AvgR is 11.98 for DualChainME, 12.71 for Holistic DiT, and 12.62 for two holistic streams.
DualChainME without $\mathcal{L}_r$ also improves on OmniME's AvgR of 13.06.
DualChainME without $\mathcal{L}_r$ trails both OmniME and OmniME$^\dagger$ on all three Test-Set recall metrics.
Adding $\mathcal{L}_r$ raises Test-Set R@1 to 32.81\% for both standalone-width Holistic DiT (unlike the wider matched variant in Table~\ref{tab:stream_ablation}) and DualChainME.
With $\mathcal{L}_r$, Test-Set AvgR is 16.13 for Holistic DiT and 11.47 for DualChainME.
The additional triplet supervision uses frozen CLIP features, separate from the TMR retriever. Replacing the second holistic stream with Stream~C lowers AvgR with or without $\mathcal{L}_r$.
The full model has the highest Unseen-Source R@1.

\noindent
\textbf{Chain stream.}
Relaxing the source restriction or removing anchoring worsens R@1 and AvgR in every setting.
On unseen sources, allowing cross-chain source attention worsens AvgR from 14.68 to 17.62.
Removing anchoring causes a larger drop in Unseen-Source R@1, to 29.53\%. Both components improve average rank, while source anchoring contributes more to unseen-source R@1.

\noindent
\textbf{Training and inference weights.}
Learning $\alpha_c$ during training improves R@1 and AvgR over a fixed weight of $0.50$ on the full test set and unseen sources. The gate mean is $0.51$, with chain means in $[0.48,0.56]$.
At inference, equal weighting ($\alpha=0.50$) beats $\alpha=0.25$, $\alpha=0.75$, and the time-averaged $\bar{\alpha}_c$ on R@1 and AvgR in all three settings (Table~\ref{tab:fusion_weight}), as Eq.~(\ref{eq:error_decomposition}) motivates. The largest R@1 gain is on unseen sources.

\FloatBarrier
\section{Conclusion}

We propose DualChainME, which separates source access from target coordination for text-based human motion editing.
Stream~H reads the full source for whole-body context, while Stream~C limits each chain to its own source tokens, reducing cross-limb source mixing.
Chains still maintain coordination through cross-chain target attention, while source anchoring retains local source detail.
Symmetric three-branch supervision trains both streams and their combination. Additional margin triplet supervision acts on the fused embedding. At inference, dual-endpoint fusion averages the clean endpoints.
Experiments on MotionFix show that DualChainME outperforms OmniME on all reported retrieval metrics. Its R@1 lead is wider on unseen sources, and unmentioned-chain deviation is lower.
The retrieval gains transfer zero-shot to STANCE Adjustment.
The full DualChainME model improves both edit accuracy and local preservation over OmniME$^\dagger$ and two holistic streams.
In the future, we will explore finer chain partitions and interactive editing with successive instructions.

\begin{acknowledgments}
The authors declare no competing financial interests or personal relationships that could appear to influence this work.
AI-assisted tools were used only for language polishing; the authors reviewed and edited the text and take full responsibility for the content.
\end{acknowledgments}

\bibliographystyle{IEEEtran}
\bibliography{main}

\appendix
\section{Supplementary Material}
\renewcommand{\thefigure}{S\arabic{figure}}
\renewcommand{\thetable}{S\arabic{table}}
\setcounter{figure}{0}
\setcounter{table}{0}

This appendix gives implementation details, full retrieval results, preservation error by distance from the edit, and qualitative cases.

\subsection{Implementation Details}

The motion representation has 207 channels covering global pelvis motion, 6D joint rotations, and local 3D joint positions. The chain partition assigns 18 channels to the root and pelvis, 36 to each leg, 45 to the spine and head, and 36 to each arm. The six chains cover all 207 channels without overlap. Stream~H uses width 384, a feed-forward width of 768, 6 attention heads, and 8 DiT blocks. Stream~C uses width 128 per chain, a feed-forward width of 256, 4 heads, and 8 DiT blocks. Cross-chain attention uses width 96 and 4 heads, and it processes target and separator tokens only. The condition encoder has 4 layers with dropout 0.1 and consumes frozen CLIP ViT-L/14 text features; the frozen encoder is excluded from parameter counts.

The chain router has hidden width 48 and produces a per-block channel-wise scale $1+\tanh(\boldsymbol{\Delta}_{c,\ell})\in(0,2)^{d}$ with $d=128$. The fusion gate has hidden width 128 with LayerNorm and SiLU, and its output layer is zero-initialized. Source anchoring has hidden width 48, a per-frame gate, and a zero-initialized per-chain scale. Training begins from equal weights with anchoring disabled. The native branch losses weight reconstruction and intermediate supervision at 1.0 each, preservation at 0.2, edit intensity at 0.05, and alignment at 0.01. For the additional triplet loss, time-pooled stream features are projected to width 384.

Ablation variants are retrained for 1,440 epochs. Stream-only, in-loop, and inference-time fusion-weight variants share one checkpoint and differ only in sampling.

\subsection{Remaining Retrieval Columns}

\begin{table}[!tb]\centering
\footnotesize
\setlength{\tabcolsep}{3pt}
\caption{Remaining MotionFix retrieval columns for the stream ablation (Batch, Test-Set, and Unseen-Source R@2/R@3, in \%).}
\label{tab:missing}
\setlength{\tabcolsep}{2pt}
\begin{tabular}{>{\raggedright\arraybackslash}p{0.24\columnwidth}>{\centering\arraybackslash}p{0.105\columnwidth}>{\centering\arraybackslash}p{0.105\columnwidth}>{\centering\arraybackslash}p{0.105\columnwidth}>{\centering\arraybackslash}p{0.105\columnwidth}>{\centering\arraybackslash}p{0.105\columnwidth}>{\centering\arraybackslash}p{0.105\columnwidth}}
\toprule
Variant & \shortstack{Batch\\R@2$\uparrow$} & \shortstack{Batch\\R@3$\uparrow$} & \shortstack{Test-Set\\R@2$\uparrow$} & \shortstack{Test-Set\\R@3$\uparrow$} & \shortstack{Unseen\\R@2$\uparrow$} & \shortstack{Unseen\\R@3$\uparrow$} \\
\midrule
Holistic & 86.25 & 91.25 & 48.42 & 59.68 & 46.06 & 56.30 \\
Matched + triplet & 83.75 & 89.58 & 46.05 & 55.53 & 44.88 & 55.51 \\
Two holistic & 89.17 & 91.88 & 47.23 & 58.30 & 45.67 & 57.48 \\
H only & 85.62 & 91.04 & 45.26 & 54.55 & 41.73 & 52.36 \\
C only & 86.67 & 90.00 & 44.86 & 54.35 & 43.70 & 51.97 \\
Non-kinematic & 87.71 & 92.50 & 48.42 & 58.10 & 48.03 & 55.51 \\
In-loop & 88.54 & 91.46 & 49.21 & \textbf{60.47} & 47.64 & 58.27 \\
\midrule
\textbf{Ours} & \textbf{89.38} & \textbf{93.54} & \textbf{50.40} & 60.28 & \textbf{49.21} & \textbf{59.06} \\
\bottomrule
\end{tabular}
\end{table}

Table~\ref{tab:missing} completes the retrieval comparison. DualChainME leads every variant on all columns except Test-Set R@3, where in-loop fusion retains a small lead (60.47\% vs.\ 60.28\%).

\subsection{Preservation Error by Distance from the Edit}

\begin{table}[!tb]\centering
\small
\setlength{\tabcolsep}{3pt}
\caption{Preservation error (cm) by distance from the edit. Adjacent chains neighbor a mentioned chain; distant chains are the rest. Comparisons are within each column. Errors are shown to three decimals. $^\dagger$~Official OmniME checkpoint.}
\label{tab:zones}
\begin{tabular}{>{\raggedright\arraybackslash}p{0.44\columnwidth}>{\centering\arraybackslash}p{0.22\columnwidth}>{\centering\arraybackslash}p{0.22\columnwidth}}
\toprule
Model & \shortstack{Adjacent\\chains$\downarrow$} & \shortstack{Distant\\chains$\downarrow$} \\
\midrule
Holistic DiT & 3.202 & 5.389 \\
OmniME$^\dagger$ & 3.111 & 5.361 \\
Two holistic streams & 3.112 & 5.255 \\
No source anchoring & 2.940 & 5.102 \\
Cross-chain source attention & 2.892 & \textbf{4.939} \\
\textbf{DualChainME (Ours)} & \textbf{2.878} & 5.019 \\
\bottomrule
\end{tabular}
\end{table}

Body-part keywords mark mentioned chains. Keyword-free instructions are excluded. Preservation error should be read together with edit error, since maintaining balance can require unmentioned chains to move. Table~\ref{tab:zones} splits preservation error by distance from the edit. DualChainME beats Holistic DiT and two holistic streams in each group. Its absolute advantage over OmniME$^\dagger$ is larger on distant chains (0.342~cm) than adjacent ones (0.233~cm). Cross-chain source attention has slightly lower distant-chain error (4.939 vs.\ 5.019~cm) but much worse retrieval (Test-Set AvgR 13.13 vs.\ 11.47). DualChainME has the lowest adjacent-chain deviation (2.878~cm) and strongest retrieval.

\begin{figure*}[!b]\centering
\includegraphics[width=0.84\textwidth]{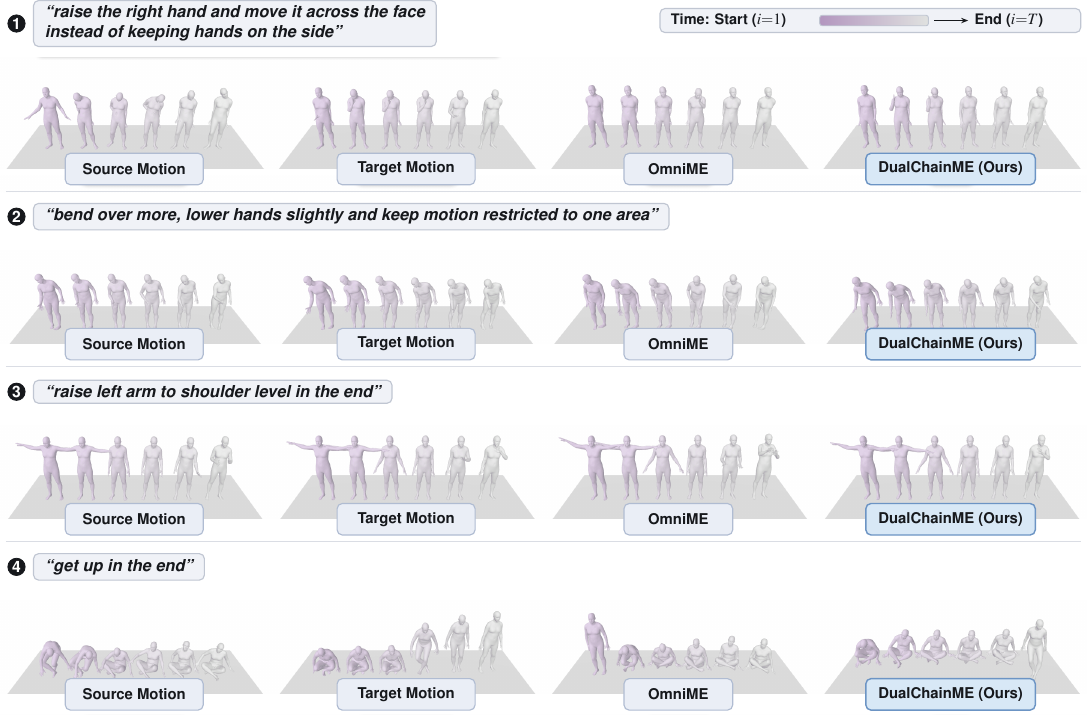}
\caption{MotionFix qualitative comparison: source, target, OmniME, and DualChainME edits from the first frame (lavender) to the last frame (light gray).}
\label{fig:qual-motionfix}
\vspace{2pt}
\includegraphics[width=0.84\textwidth]{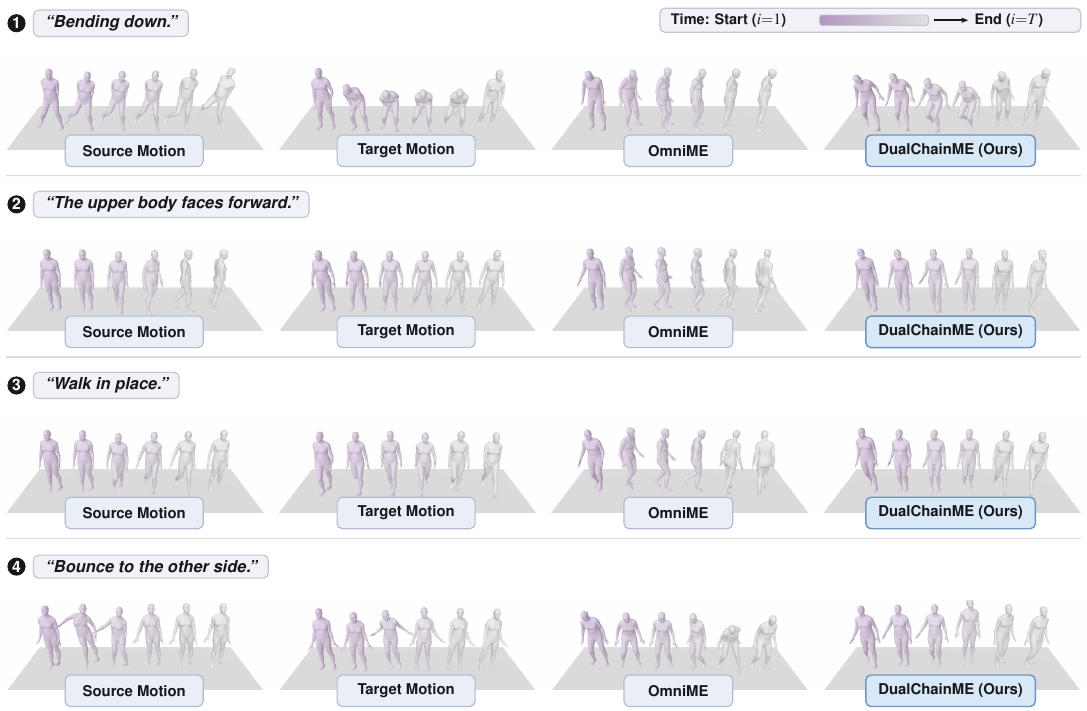}
\caption{Zero-shot STANCE Adjustment qualitative comparison, trained only on MotionFix: source, target, OmniME, and DualChainME edits from the first frame (lavender) to the last frame (light gray).}
\label{fig:qual-stance}
\end{figure*}

\subsection{Additional Qualitative Cases}

Figure~\ref{fig:qual-motionfix} shows further MotionFix cases. In \emph{bend over more}, OmniME straightens up late while DualChainME stays bent forward. In \emph{raise left arm to shoulder level in the end}, OmniME raises both hands while DualChainME lifts only the left wrist in the final frame.

Figure~\ref{fig:qual-stance} shows zero-shot STANCE cases. In \emph{The upper body faces forward}, OmniME leaves the torso turned while DualChainME faces forward. In the middle frames of \emph{Bounce to the other side}, the torso appears higher with DualChainME than with OmniME. As in the main text, DualChainME follows the edit, keeps whole-body coordination, and reduces unmentioned-chain deviation.

\end{document}